\documentclass{article}
\PassOptionsToPackage{sort&compress}{natbib}
\usepackage[preprint]{corl_2026} 

\usepackage{amsmath,amssymb,bm}
\usepackage{graphicx}
\usepackage{booktabs}
\usepackage{multirow}
\usepackage[table]{xcolor}
\usepackage{enumitem}
\usepackage{wrapfig}
\usepackage{microtype}
\usepackage[font=small,labelfont=bf,skip=4pt]{caption}

\newcommand{\rev}[1]{#1} 
\DeclareRobustCommand{\revision}[1]{#1}
\newcommand{\vs}{\bm{s}}
\newcommand{\vsd}{\bm{s}^{*}}
\newcommand{\ve}{\bm{e}}
\newcommand{\vu}{\bm{u}}
\newcommand{\vq}{\bm{q}}
\newcommand{\dhat}{\hat{\bm{d}}}
\newcommand{\Ours}{VSAP}
\newcommand{\Nodob}{\Ours{} w/o DOB}
\newcommand{\MD}{MPC\,+\,DOB}
\definecolor{oursrow}{HTML}{EAF2FA}

\input{figs/data/numbers.tex}

\title{VSAP: Visual Servoing as Policies ---\\Agentic Design for Real-Time Manipulation}

\author{%
  Tianqi Zhu$^{1,2,*}$, Jiangtong Wang$^{1,*}$, Cong Li$^{1,*}$, Jianliang Mao$^{3}$, and Jun Yang$^{1,\dagger}$\\[4pt]
  \normalfont\small $^{1}$The Hong Kong University of Science and Technology (Guangzhou)\\
  \normalfont\small $^{2}$Southeast University\qquad $^{3}$Shanghai University of Electric Power\\[2pt]
  \normalfont\small $^{*}$These authors contributed equally.\qquad $^{\dagger}$Corresponding author.}
\makeatletter
\if@preprinttype
  \hypersetup{pdfauthor={Tianqi Zhu, Jiangtong Wang, Cong Li, Jianliang Mao, and Jun Yang}}
\fi
\makeatother

\begin{document}
\maketitle

\begin{abstract}
Deployed manipulation policies and robot-use agents struggle to react to runtime disturbances. Large policies execute open-loop action chunks between slow inferences, and reasoning agents think far too slowly for a feedback loop.
Classical controllers close feedback loops in milliseconds once they have suitable visual targets and constraints. An agent can supply these offline and turn complex manipulation tasks into visual servoing problems instead of acting in the loop itself.
We propose Visual Servoing as Policies (\Ours{}), an architecture in which an offline agent builds a digital twin from real observations.
The agent then selects image features and their references before compiling physical models, limits, and phase logic into a declarative task specification.
A fixed model predictive controller (MPC) then runs this task specification on the robot in real time, using a disturbance observer (DOB) to account for target motion and unmodeled dynamics.
With task specifications scripted from one human demonstration, \Ours{} achieves state-of-the-art performance on LIBERO-Dynamic.
In addition, we conduct real-robot experiments to verify the feasibility of real-world deployment.
Project page with videos: \url{https://vsap-robot.github.io}
\end{abstract}

\providecommand{\keywords}[1]{\par\textbf{Keywords:} #1\par}
\section{Introduction}
\label{sec:intro}

Recent generalist manipulation centers on vision-language-action (VLA) models~\citep{brohan2023rt2,kim2024openvla,pi05} that map observations and instructions to actions, world-action models (WAM)~\citep{du2023unipi,li2025uva,yuan2026fastwam} that predict future states alongside actions, and robot-use agents (RUA) that place a reasoning model inside the control loop~\citep{jia2026agp,yuan2026unirobotagent,guo2026fastrua}.
Despite broad semantic coverage, deployed policies and online agents struggle to close the feedback loop in real time.
Even with faster inference~\citep{kim2025oft,black2025rtc}, large VLAs and WAMs execute open-loop action chunks between updates, while an in-loop agent needs far longer than one servo tick to reason.
Furthermore, imitation policies rely on costly real-world demonstrations that rarely capture runtime disturbances such as an external nudge, a slipping grasp or a moving target, and neural weights enforce neither joint limits nor geometric tolerances directly.

\suppressfloats[t]
\begin{figure}[t]
  \centering
  \includegraphics[width=\textwidth]{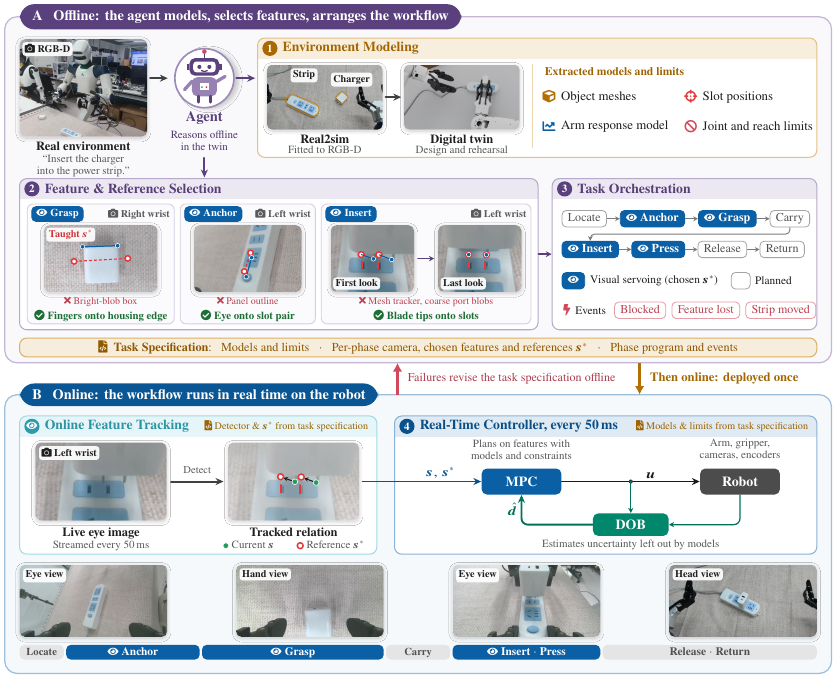}
  \caption{\textbf{\Ours{}: Agents should design controllers, not be them.}
  In panel A, the agent works offline. It builds a digital twin, selects features and references, and writes a task specification. In panel B, the controller acts in real time.}
  \label{fig:overview}
\end{figure}

Real-to-sim-to-real (R2S2R) methods reduce real-world data needs by building digital twins from sparse observations~\citep{torne2024rialto,dai2024cousins}.
Agents powered by models such as GPT Astra can construct these twins, diagnose failed rollouts, and synthesize policies or code~\citep{liang2023cap,gu2026r2w2r,jiang2026pixelcode}.
Yet existing R2S2R and agentic systems still deploy a trained policy or reasoning agent online, leaving the real-time feedback gap open.

\textbf{Agents should design controllers, not be them.} An image-to-action policy such as Diffusion Policy~\citep{chi2023diffusion} selects motions that make the current view resemble successful demonstrations, functioning like image-based visual servoing~\citep{hutchinson1996tutorial,chaumette2006vs1} with an implicit error, gain, and phase schedule.
Classical control runs this feedback loop in milliseconds, pairing model predictive control (MPC)~\citep{rawlings2017mpc,allibert2010predictive} to optimize constrained actions with a disturbance observer (DOB)~\citep{ohnishi1996motion,chen2016dobc} to cancel unmodeled motion and dynamics.
What classical visual servoing lacks is task knowledge: which landmarks to track, what reference completes each phase, how the arm responds, and when to switch phases.
Agentic R2S2R supplies this knowledge offline.

We propose Visual Servoing as Policies (\Ours{}), a manipulation architecture that separates offline agentic design from real-time feedback control, as Fig.~\ref{fig:overview} shows.
An agent works offline in a harness, a workspace with simulation, rendering and verification tools.
It builds a digital twin from camera views, selects image features and their references for each servoed phase, and arranges the phases into a program.
It records this knowledge in a declarative task specification rather than in network weights.
A fixed \MD{} controller then runs the task specification on the robot in real time.
When a rollout fails, the agent revises the task specification offline, as in agentic R2S2R~\citep{gu2026r2w2r}, and the control law stays fixed.

Our contributions are threefold:
\begin{enumerate}[label=\arabic*.,leftmargin=*,itemsep=1pt,topsep=2pt]
  \item Deployed policies and in-loop agents react too slowly for feedback control, while classical controllers lack task knowledge. \Ours{} uses an offline agent in a digital twin to write models, limits, visual targets, and phase logic into a task specification. A fixed controller runs this specification in real time, reacting to runtime disturbances without policy training or in-loop reasoning.
  \item In \Ours{}, the agent could specify ``align the charger blades with the slots'' rather than ``move the charger 3\,cm to the left.'' If the power strip shifts, the alignment goal stays the same. The controller uses each new image to determine which way to move and how far. The agent checks in the twin that the chosen features remain visible until contact. With task specifications built under supervision in the harness, an Astribot S1 can complete markerless manipulation tasks.
  \item \Ours{} responds in real time to dynamic disturbances such as moving targets. It achieves state-of-the-art performance on LIBERO-Dynamic~\citep{ren2026liberodynamic}, with a success rate of \sr{mpcdob}{all}\% against 69.3\% for the best published policy.
\end{enumerate}
\section{Related Work}
\label{sec:related}

\textbf{Vision-Language-Action Models.}\label{sec:related-rua}
VLAs learn to map camera images and natural language instructions to robot actions by adapting pretrained vision-language models to robot demonstrations.
RT-2 and OpenVLA represent actions as discrete tokens~\citep{brohan2023rt2,kim2024openvla}, while $\pi_0$ and $\pi_{0.5}$ generate short sequences of continuous actions~\citep{pi0,pi05}.
\revision{VLA-JEPA learns action representations from video by predicting future visual features rather than pixels~\citep{sun2026vlajepa}.}
For humanoid control, GR00T N1 pairs a vision-language model with a separate action module~\citep{nvidia2025gr00t}.
Real-time chunking~\citep{black2025rtc} and asynchronous execution~\citep{shukor2025smolvla,tang2025vlash} let the robot execute one action sequence while the model predicts the next.
Recent benchmarks test how well these policies generalize to new initial states and instructions~\citep{fei2025liberoplus,zhou2025liberopro} or adapt to objects that move during manipulation~\citep{xie2026dynamicvla,ren2026liberodynamic}.

\textbf{World Action Models.}
WAMs couple a predictive model of future observations with action generation.
GR-1 and GR-2 pretrain on large-scale video generation and then predict future frames and actions together~\citep{wu2023gr1,cheang2024gr2}.
Seer and the Video Prediction Policy act through inverse dynamics on predicted visual states or predictive video representations~\citep{tian2024seer,hu2024vpp}, while PAD, UVA and Unified World Models denoise future images and actions jointly~\citep{guo2024pad,li2025uva,zhu2025uwm}, and WorldVLA generates images and actions autoregressively in one model~\citep{cen2025worldvla}.
Video world models also plan or supply data. UniPi plans by generating text-conditioned video~\citep{du2023unipi}, UniSim learns an interactive real-world simulator~\citep{yang2023unisim}, V-JEPA~2 plans in a self-supervised latent space~\citep{assran2025vjepa2}, DreamGen synthesizes robot training data with video world models~\citep{jang2025dreamgen}, and Ctrl-World and Genie Envisioner act as controllable simulators for evaluating and improving policies~\citep{guo2025ctrlworld,liao2025genie}.
Fast-WAM questions whether a WAM needs to imagine the future at test time~\citep{yuan2026fastwam}.

\textbf{Robot-Use Agents.}
As multimodal foundation models improve at spatial reasoning and code generation, RUAs can tackle unfamiliar manipulation tasks without task-specific training~\citep{jia2026agp,yuan2026unirobotagent}.
With the AMP1 harness held fixed, replacing Claude Opus~4.5 with Opus~5.5 raised the success rate on RoboLab-120 from 35.2\% to 82.8\%~\citep{bagherieh2026amp}.
RUAs differ in how they turn reasoning into motion. In OpenRUA, a coding agent writes programs that read sensor data and command the robot through its native ROS~2 interface~\citep{chu2026openrua}.
In ManipISA, the model specifies motion targets, while a separate execution layer computes the motions and reports whether the robot reached each target~\citep{ye2026manipisa}.
To speed up this loop, Fast-RUA trains agents to reason concisely~\citep{guo2026fastrua}, while SpecRUA prepares likely tool calls as the robot moves~\citep{qian2026specrua}.

\textbf{R2S2R.}\label{sec:related-r2s2r}
These methods build interactive scenes from sparse observations to cut real-world data collection. RialTo reconstructs scenes for RL~\citep{torne2024rialto}, digital cousins retrieve semantically matched assets with varied geometry~\citep{dai2024cousins}, URDFormer infers articulated scenes from images~\citep{chen2024urdformer}, and other systems generate code for the joints between parts~\citep{mandi2024real2code,le2024articulate}.
Radiance fields~\citep{mildenhall2020nerf} and 3D Gaussian splatting~\citep{kerbl2023gaussians} render novel views, and Gaussian-splatting simulators render camera images for policy training~\citep{qureshi2025splatsim,li2024robogsim,wu2025rlgsbridge}. Domain randomization samples physical variation~\citep{tobin2017dr,peng2018dynrand,openai2019rubik}.
Agents also generate tasks~\citep{wang2024robogen} and automate twin construction, as in Real2Worlds2Real~\citep{gu2026r2w2r}, where an agent calibrates twins and cousins from execution feedback and saves reusable skills.
These pipelines still deploy a trained policy or the agent itself on the robot.

\textbf{Visual Servoing.}\label{sec:related-vs}\label{sec:related-dist}
Visual servoing combines classical computer vision with feedback control to guide robot motion~\citep{espiau1992servo,hutchinson1996tutorial,chaumette2006vs1}.
Image-based visual servoing uses image features directly as feedback, without requiring an estimate of the target's full 3D pose.
In each frame, the controller compares the observed and desired feature positions. It adjusts the robot's motion in real time to reduce this error as the target moves~\citep{papanikolopoulos1993tracking,shahriari2013moving}.
MPC and DOBs complement each other in visual servoing: MPC plans corrections within the robot's motion limits~\citep{lazar2009predictive,allibert2010predictive}, while DOBs compensate for target motion and unmodeled dynamics~\citep{ohnishi1996motion,chen2016dobc}.

\section{Method}
\label{sec:method}

\Ours{} uses agentic R2S2R offline to configure a real-time controller rather than a learned policy, as Fig.~\ref{fig:overview} shows.
Guided by the harness of Sec.~\ref{sec:harness}, the agent builds a digital twin in Step~1, selects visual features and references in Step~2, and arranges task phases in Step~3, as described in Secs.~\ref{sec:build}--\ref{sec:logic}, recording all outputs in a declarative task specification of models and limits, a per-phase camera with chosen features and references, and a phase program with events.
In Step~4, a fixed MPC with a DOB runs this task specification on the robot in real time, as described in Sec.~\ref{sec:controller}.

\subsection{Agentic Harness and Experience Summary}
\label{sec:harness}
\label{sec:distill}

The harness is the offline workspace where the agent designs and tests a task specification. It stores the digital twin, the current specification, and a record of each trial.
The agent uses the twin to render camera views, simulate robot motions, and check for collisions before trying a motion on hardware.
After each design step, the agent starts with bench checks and dry runs, then tests the specification in the twin before proceeding to the robot.
If a check fails, the agent reviews the trial to identify the cause, revises the task specification, and repeats the check. The controller stays fixed throughout.
The agent summarizes each failure by recording the symptom, its cause, and the verified fix. For later tasks, it reuses the lesson rather than copying task-specific parameters.
For example, if the gripper obscures an object's outline near contact, the agent can test which smaller landmarks remain visible throughout the approach.

\subsection{Step 1: Environment Modeling}
\label{sec:build}
\label{sec:spec}

\begin{figure}[t]
  \centering
  \includegraphics[width=\textwidth]{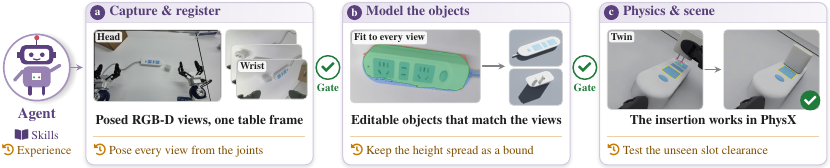}
  \caption{\textbf{Step 1: Environment modeling for charger insertion.} The agent registers views, fits object models, and checks contact physics in the digital twin while recording lessons for reuse.}
  \label{fig:buildsim}
\end{figure}

In Step~1, the agent builds and validates a digital twin of the robot's workspace and records the object models, actuation gains, and kinematic limits in the task specification.
The agent starts with camera views of the scene and the robot's joint states at the time of each capture.
It aligns the views in a common workspace frame using robot kinematics and camera transforms, which can be obtained through hand-eye calibration~\citep{tsai1989handeye}.
The agent can segment objects~\citep{kirillov2023sam,ravi2024sam2}, track their poses across views~\citep{wen2024foundationpose,wen2023bundlesdf}, and initialize meshes from single images~\citep{xu2024instantmesh}.
It then refines the geometry of surfaces involved in grasping or contact and estimates bounds on clearances that the cameras cannot directly observe.
To model the robot, the agent identifies joint limits and estimates actuation gains from the arm's measured response to motion commands~\citep{ljung1999sysid,gautier2014gains}.
Before designing the controller, the agent tests whether the intended motions and contacts are feasible in the twin using MuJoCo~\citep{todorov2012mujoco} or the PhysX solver in Isaac Gym~\citep{makoviychuk2021isaacgym,narang2022factory}.
For example, in the charger insertion task shown in Fig.~\ref{fig:buildsim}, the agent fits the charger housing, blades, and outlet slots to multiple RGB-D views, then checks whether the blades can enter the slots across different physics solver settings.

\subsection{Step 2: Feature and Reference Selection}
\label{sec:features}
\label{sec:sync}
\label{sec:hardware}

\begin{figure}[t]
  \centering
  \includegraphics[width=\textwidth]{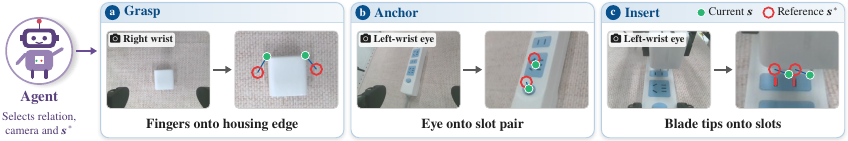}
  \caption{\textbf{Step 2: Feature and reference selection.} For each servoed phase, the agent chooses a camera and two features to align.
  In these hardware images, dots mark current features $\vs$ and rings mark references $\vsd$.}
  \label{fig:twinfeat}
\end{figure}

\revision{Using the twin from Step~1, the agent defines a visual goal for each servoed phase $\phi$.
Consider the charger insertion task in Fig.~\ref{fig:twinfeat}. To grasp the charger, the robot aligns the gripper fingers with the housing in the right wrist view. To insert it, the robot aligns the blade tips with the outlet slots in the left wrist view.
The agent autonomously writes code to detect these features.}

\revision{To select a camera and detector that can track both features up to contact, the agent compares detection rates and outlier frequencies across views rendered in the twin.
For insertion, the blade-tip detector passes these checks up to slot entry, whereas a mesh-based tracker does not.}

\revision{The agent then uses successful rehearsals in the twin to define the desired alignment. For each keypoint $i$, it records the desired offset $\bm{r}^*_i$ relative to the target.
In each image, target landmarks define a frame with origin $\bm{o}_t$ and axes $\bm{F}_t$. Let $\vs_t \in \mathbb{R}^{2n}$ collect the normalized image coordinates of $n$ keypoints. The references and alignment error are}
\begin{equation}
  \vsd_{i,t} = \bm{o}_t + \bm{F}_t\,\bm{r}^*_i , \qquad \ve_t = \vs_t - \vsd_t .
  \label{eq:ref}
\end{equation}
\revision{At deployment, the detectors and controller update this error without the agent. If fewer than $n_{\min}$ keypoints are detected, a visibility guard signals an event to the phase program in Step~3.}

\subsection{Step 3: Task Orchestration}
\label{sec:logic}

\begin{figure}[t]
  \centering
  \includegraphics[width=\textwidth]{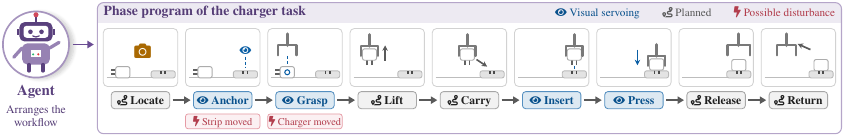}
  \caption{\textbf{Step 3: Task orchestration for charger insertion.} Eyes mark servoed phases and red tags mark disturbances.}
  \label{fig:logic}
\end{figure}

In Step~3, the agent decides when to follow a planned motion and when to use visual feedback. It records the phase sequence, completion tests, and recovery actions in the task specification.
For example, in charger insertion (Fig.~\ref{fig:logic}), the Carry phase moves the charger to a waypoint above the outlet. Once the hand reaches this waypoint, the program switches to Insert, where the controller uses the left wrist camera to align the blade tips with the slots.
If the blades are blocked, the robot retracts slightly, shifts to the next offset, and retries insertion rather than advancing to Press.

The agent encodes the program as a finite-state machine with two types of phases, $\Phi = \Phi_{\mathrm{vs}} \cup \Phi_{\mathrm{pp}}$.
In a visual servoing phase $\phi \in \Phi_{\mathrm{vs}}$, the controller uses the camera and feature references selected in Step~2 to reduce the image error $\ve_t$ in Eq.~\eqref{eq:ref}.
In a point-to-point phase $\phi \in \Phi_{\mathrm{pp}}$, the hand moves to a waypoint pose $\bm{x}_\phi$ rehearsed in the twin. The program may also command the gripper to open or close.
At each control tick, the program checks whether the active phase meets its completion test $c_\phi$ or an event $\varepsilon_t$ has occurred:
\begin{equation}
  c_\phi =
  \begin{cases}
    \|\ve_t\| \le \epsilon_\phi , & \phi \in \Phi_{\mathrm{vs}} , \\
    \|\bm{x}_t - \bm{x}_\phi\| \le \epsilon_\phi , & \phi \in \Phi_{\mathrm{pp}} ,
  \end{cases}
  \qquad
  \phi_{t+1} =
  \begin{cases}
    \mathrm{next}(\phi_t) & \text{if } c_{\phi_t} \text{ holds} , \\
    \delta(\phi_t, \varepsilon_t) & \text{if an event } \varepsilon_t \text{ occurs} , \\
    \phi_t & \text{otherwise} ,
  \end{cases}
  \label{eq:phase}
\end{equation}
Here $\bm{x}_t$ is the current hand pose and $\epsilon_\phi$ is the completion threshold for the image or pose error, depending on the phase.
The default transition $\mathrm{next}(\phi_t)$ advances to the next phase. For events such as lost features, a missed grasp, blocked contact, or a timeout, $\delta(\phi_t,\varepsilon_t)$ selects the recovery action or alternate phase specified by the agent.
Otherwise, the controller continues the current phase. The control law remains fixed throughout.

\subsection{Step 4: Real-Time Control with MPC and DOB}
\label{sec:controller}
\label{sec:mpc}
\label{sec:dob}

\begin{figure}[t]
  \centering
  \includegraphics[width=\textwidth]{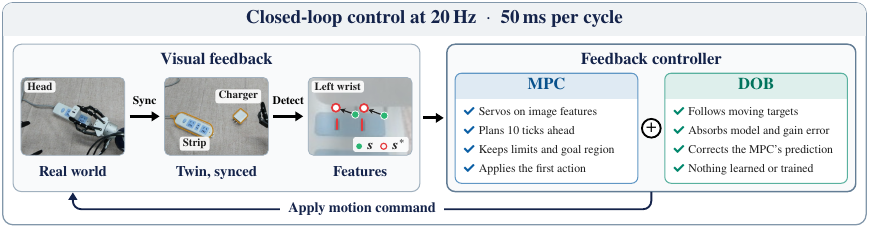}
  \caption{\textbf{Step 4: Real-time control with MPC and DOB.} \revision{The entire feedback loop, from feature detection to motion commands, runs at 20\,Hz.}}
  \label{fig:realtime}
\end{figure}

Given live images, proprioception, and the task specification, Step~4 outputs constrained commands $\vu_0$ every $\Delta t = 50$\,ms. In Fig.~\ref{fig:realtime}, for example, the twin and wrist camera track charger features $\vs_t$ against references $\vsd_t$.
The matrix $\bm{G}$ combines the interaction matrix~\citep{chaumette2006vs1} with the identified actuation gains to predict how motion $\vu_t$ shifts the image features.
The DOB~\citep{ohnishi1996motion,umeno1991robust} estimates the disturbance $\bm{d}_t$ by applying a unit-gain low-pass filter $Q$ to the difference between the observed and predicted feature shifts:
\begin{equation}
  \vs_{t+1} = \vs_t + \bm{G}\,\vu_t + \bm{d}_t , \qquad
  \dhat_t = Q\big(\vs_t - \vs_{t-1} - \bm{G}\,\vu^{\mathrm{meas}}_{t-1}\big) ,
  \label{eq:fdob}
\end{equation}
where $\vu^{\mathrm{meas}}_{t-1}$ is the proprioceptively measured end-effector motion over tick $t-1$.
Holding $\dhat_t$ over $N$ steps from $\hat{\vs}_0 = \vs_t$, MPC enforces speed bounds $\mathcal{U}$, joint limits $\mathcal{Q}$, and goal region $\mathcal{R}$ on $\bm{p}_{k+1}$, with control weight $r > 0$:
\begin{equation}
  \begin{aligned}
  \min_{\vu_{0:N-1}} \;& \sum_{k=0}^{N-1} \Big( \|\hat{\vs}_{k+1} - \vsd_{t+k+1}\|^2 + r\,\|\vu_k\|^2 \Big) \\
  \text{s.t.} \;& \hat{\vs}_{k+1} = \hat{\vs}_k + \bm{G}\,\vu_k + \dhat_t,\;\;
  \vu_k \in \mathcal{U},\;\; \vq_{k+1} \in \mathcal{Q},\;\; \bm{p}_{k+1} \in \mathcal{R}.
  \end{aligned}
  \label{eq:mpccost}
\end{equation}
For $N{=}10$, we timed 159 control steps of the moving-bowl episode in Fig.~\ref{fig:dobep} on an Intel Core Ultra~7 270K Plus CPU.
The median time to formulate and solve Eq.~\eqref{eq:mpccost} with OSQP~\citep{stellato2020osqp}, including solver setup, was 2.50\,ms per step.
\section{Experiments}
\label{sec:exp}

\rev{We compare \Ours{} with learned policies in Sec.~\ref{sec:exp-main}, evaluate disturbance compensation in
Sec.~\ref{sec:exp-dob} and test real-robot transfer in Sec.~\ref{sec:exp-real}.}

\subsection{Benchmark Comparison on LIBERO-Dynamic}
\label{sec:exp-main}
\label{sec:exp-setup}

\begin{table}[t]
\centering\footnotesize
\caption{\rev{\textbf{Success rates in percent on LIBERO-Dynamic.} The 40 tasks span 1{,}800 official episodes, 600 per speed.
All baseline results in panel~(a) come from LIBERO-Dynamic~\citep{ren2026liberodynamic}. Bold marks the best results.}}
\label{tab:main}
\vspace{2pt}
\centering
a. Comparison with learned policies\\[2pt]
\setlength{\tabcolsep}{5pt}
\begin{tabular}{@{}lcccc@{}}
\toprule
Method & 0.03\,m/s & 0.06\,m/s & 0.09\,m/s & All \\
\midrule
OpenVLA-OFT~\citep{kim2025oft}, $K{=}4$ & 34.3 & 26.8 & 20.7 & 27.3 \\
$\pi_0$~\citep{pi0}, $K{=}8$ & 36.2 & 32.7 & 25.7 & 31.5 \\
FastWAM~\citep{yuan2026fastwam}, $K{=}8$ & 34.2 & 32.5 & 29.5 & 32.1 \\
VLA-JEPA~\citep{sun2026vlajepa}, $K{=}4$ & 41.0 & 37.5 & 28.7 & 35.7 \\
FastWAM-Joint~\citep{yuan2026fastwam}, $K{=}8$ & 49.3 & 39.5 & 33.0 & 40.6 \\
$\pi_{0.5}$~\citep{pi05}, sync, zero latency, $K{=}8$ & 57.7 & 49.8 & 43.7 & 50.4 \\
$\pi_{0.5}$~\citep{pi05}, VLASH delay-aware, $K{=}4$ & 65.7 & 54.7 & 46.0 & 55.4 \\
$\pi_{0.5}$~\citep{pi05}, $K{=}4$ & 64.8 & 57.5 & 51.2 & 57.8 \\
FastWAM-Joint~\citep{yuan2026fastwam} + history, dynamic fine-tuning & -- & -- & -- & 67.1 \\
$\pi_{0.5}$~\citep{pi05}, mixed data, dynamic fine-tuning & -- & -- & -- & 69.3 \\
\midrule
\rowcolor{oursrow} \Ours{} & \textbf{\sr{mpcdob}{03}} & \textbf{\sr{mpcdob}{06}} & \textbf{\sr{mpcdob}{09}} &
  \textbf{\sr{mpcdob}{all}} \\
\bottomrule
\end{tabular}\\[5pt]
b. Ablation of disturbance compensation, by suite and speed\\[2pt]
\setlength{\tabcolsep}{4.5pt}
\begin{tabular}{@{}lcccc|ccc|c@{}}
\toprule
Method & Object & Spatial & Goal & Long & 0.03\,m/s & 0.06\,m/s & 0.09\,m/s & All \\
\midrule
\Nodob{} & \sus{mpc}{object}{all} & \sus{mpc}{spatial}{all} & \sus{mpc}{goal}{all} & \sus{mpc}{long}{all} &
  \sr{mpc}{03} & \sr{mpc}{06} & \sr{mpc}{09} & \sr{mpc}{all} \\
\rowcolor{oursrow} \Ours{} & \textbf{\sus{mpcdob}{object}{all}} & \textbf{\sus{mpcdob}{spatial}{all}} &
  \textbf{\sus{mpcdob}{goal}{all}} & \textbf{\sus{mpcdob}{long}{all}} & \textbf{\sr{mpcdob}{03}} &
  \textbf{\sr{mpcdob}{06}} & \textbf{\sr{mpcdob}{09}} & \textbf{\sr{mpcdob}{all}} \\
\bottomrule
\end{tabular}
\end{table}

\rev{We evaluate on LIBERO-Dynamic~\citep{ren2026liberodynamic}, since it tests reaction to runtime disturbances on the
standard LIBERO tasks~\citep{liu2023libero} and provides published VLA and WAM results on the same official episodes.
During execution, a hidden carrier moves the targets of the 40 tasks along straight, curved or zigzag paths. Each path has 5 reviewed trajectories and 3 speeds,
for 1{,}800 episodes per controller. The official synchronous runner stops at success or after 600 steps. Twenty-six
tasks require a single pick and place. The other 14 involve two objects, a drawer, a stove knob, a microwave door
or a push. We use the demonstration to split each of these tasks into a sequence of picks and contacts.
\revision{We evaluate \Ours{} on the official episodes and take all baseline scores in Table~\ref{tab:main}a directly from LIBERO-Dynamic~\citep{ren2026liberodynamic}.}
\revision{The action horizon $K$ specifies how many actions the benchmark retains from each predicted sequence. For $K{=}4$, it keeps the first four actions.}
For \Ours{}, we assume that both cameras provide exact image features.
We obtain these features by projecting 3D keypoints into each camera view using ground-truth poses from the simulator.
We run \Ours{} with zero simulated latency. The VLAs and WAMs in
Table~\ref{tab:main}a use 50 LIBERO demonstrations per task. Unless noted, they run asynchronously with calibrated
latency at their best action horizon~$K$. Only overall rates are available for the two models fine-tuned on dynamic
data. \Ours{} uses one demonstration per task, so this is not a controlled ranking. We used trajectory 0, one fifth of
the data, for development.}

\rev{\Ours{} achieves \sr{mpcdob}{all}\% overall and outperforms every published policy at each
reported speed. Overall, $\pi_{0.5}$ reaches 57.8\% and the two models fine-tuned on dynamic data reach 69.3\% and
67.1\%. Our success rate drops least as speed rises. At 0.09\,m/s, we retain \keep{mpcdob}\% of our success rate at
0.03\,m/s, compared with 79\% for $\pi_{0.5}$.
Synchronous $\pi_{0.5}$ reaches only 50.4\% at zero latency, so
latency alone cannot explain the gap.}

\subsection{Handling Uncertainty with Disturbance Compensation}
\label{sec:exp-dob}

\begin{figure}[t]
  \centering
  \includegraphics[width=\textwidth]{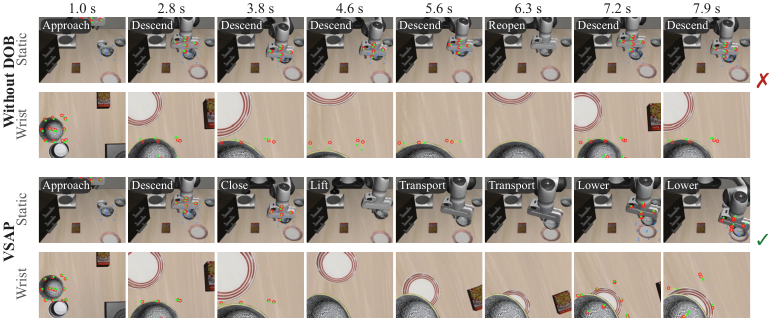}
  \caption{\rev{\textbf{Grasping a moving bowl.} Without disturbance compensation, the hand trails the bowl and keeps reopening until
  timeout. With compensation, it grasps immediately and places the bowl in 8.0\,s.}}
  \label{fig:dobep}
\end{figure}

\rev{To evaluate disturbance compensation, \Nodob{} sets $\dhat$ to zero in the MPC predictions and disables compensation in the applied commands. The task specification,
constraints, two cameras and phase logic stay the same. Both controllers measure features and solve the QP every
50\,ms. The gap widens as the target speeds up, as Table~\ref{tab:main}b shows.
Disturbance compensation raises overall success from
\sr{mpc}{all}\% to \sr{mpcdob}{all}\%. Table~\ref{tab:main}b shows that it helps in every suite and with the wrist camera
alone. The robot opens a moving drawer in \tsk{mpc}{goal}{00} of 45 episodes without compensation and
\tsk{mpcdob}{goal}{00} with compensation.}

\rev{Without $\dhat$, the hand lags behind the target. As speed rises, median approach error
grows from \lag{mpc}{03} to \lag{mpc}{06} and then \lag{mpc}{09}\,mm. With compensation, it stays at
\lag{mpcdob}{03}--\lag{mpcdob}{09}\,mm. Missed grasps dominate without compensation, accounting for
\fail{mpc}{nograsp} of \fail{mpc}{all} failures, compared with \fail{mpcdob}{nograsp} of \fail{mpcdob}{all} with
compensation. Median completion time also falls from \tdone{mpc}{all}\,s to \tdone{mpcdob}{all}\,s for successful episodes.
On held-out trajectory 3, a curved path at 0.06\,m/s, measuring every tick is not enough. Disturbance compensation closes the gap, as
Fig.~\ref{fig:dobep} shows.}

\subsection{Real-World Deployment}
\label{sec:exp-real}

\begin{figure}[t]
  \centering
  \includegraphics[width=0.97\textwidth]{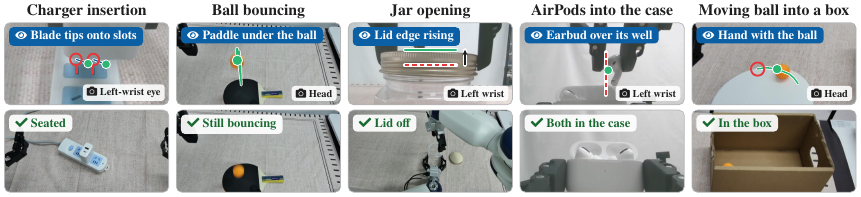}
  \caption{\rev{\textbf{Tasks completed on the Astribot S1.} The top row shows the servo camera view with current features $\vs$
  in green and references $\vsd$ in red. The bottom row shows each completed task.}}
  \label{fig:realtasks}
\end{figure}

\rev{We used GPT-6.3 Astra with reasoning effort set to High as the offline agent for \Ours{} and deployed the resulting task specifications on an Astribot S1 without visual markers.
As shown in Fig.~\ref{fig:realtasks}, the robot plugged a charger into a power strip, bounced a ping-pong ball, opened a jar, placed an AirPod in its charging case, and transferred a moving ball from a turntable to a box.}
\section{Conclusion, Limitations, and Future Work}
\label{sec:conclusion}
\label{sec:limits}

\Ours{} separates offline task design from real-time visual servoing. An agent designs the task specification in a digital twin, and a fixed MPC with a DOB corrects the robot's motion during execution.
Without policy training, \Ours{} achieves a success rate of \sr{mpcdob}{all}\% on LIBERO-Dynamic and can perform markerless manipulation tasks on an Astribot S1.
Despite these results, \Ours{} has two practical limitations.
First, deploying \Ours{} on a new task is time-consuming: offline planning and testing typically take 1--3 hours per task.
Second, although the controller can correct motion within a phase, it cannot revise the fixed phase sequence when a disturbance invalidates the plan.
Future work will focus on handling such task-level disturbances by revising the remaining sequence of phases during execution.
For example, if the robot drops an object in transit, it should locate and grasp the object again before resuming transport.

\clearpage

\bibliography{refs}

\end{document}